\documentclass[twocolumn]{article}

\usepackage{preprint}
\usepackage[utf8]{inputenc}
\usepackage[T1]{fontenc}
\usepackage[numbers,square]{natbib}
\usepackage{microtype}
\usepackage{graphicx}
\usepackage{xcolor}
\usepackage{booktabs}
\usepackage{colortbl}
\usepackage{multirow}
\usepackage{adjustbox}
\usepackage{subcaption}
\usepackage{algorithm}
\usepackage{algpseudocode}
\usepackage{titlesec}
\usepackage[colorlinks=true,linkcolor=black,urlcolor=blue,citecolor=cyan,anchorcolor=black]{hyperref}

\usepackage{amsmath,amsfonts,bm}

\def\eqref#1{equation~\ref{#1}}

\def\1{\bm{1}}

\DeclareMathAlphabet{\mathsfit}{\encodingdefault}{\sfdefault}{m}{sl}
\SetMathAlphabet{\mathsfit}{bold}{\encodingdefault}{\sfdefault}{bx}{n}

\titlespacing\section{0pt}{12pt plus 3pt minus 3pt}{1pt plus 1pt minus 1pt}
\titlespacing\subsection{0pt}{10pt plus 3pt minus 3pt}{1pt plus 1pt minus 1pt}
\titlespacing\subsubsection{0pt}{8pt plus 3pt minus 3pt}{1pt plus 1pt minus 1pt}

\newcommand{\iclrrevisioncolor}{black}

\title{PointSimAD: Training-free Zero-shot 3D Anomaly Detection via Intrinsic Self-similarity}

\newcommand{\pointsimadAuthorBlock}{%
  \begin{minipage}{0.96\textwidth}
    \centering\normalfont\normalsize
    \textbf{Kaiqiang Li, Jin Wan\textsuperscript{*}, Mingle Zhou, Min Li,
    Delong Han, Jiachen Li, and Gang Li\textsuperscript{*}}\par
    \vspace{4pt}
    \small
    Key Laboratory of Computing Power Network and Information Security,
    Ministry of Education, Shandong Computer Science Center
    (National Supercomputer Center in Jinan), Qilu University of Technology
    (Shandong Academy of Sciences), Jinan, China\par
    Shandong Provincial Key Laboratory of Computing Power Internet and Service
    Computing, Shandong Fundamental Research Center for Computer Science,
    Jinan, China\par
    \textsuperscript{*}Co-corresponding authors.
  \end{minipage}%
}
\author{\pointsimadAuthorBlock}

\date{}

\begin{document}

\twocolumn[
  \begin{@twocolumnfalse}
    \maketitle
    \thispagestyle{empty}
\begin{abstract}
Zero-shot 3D anomaly detection (ZS-3DAD) aims to detect and localize anomalies in unseen object categories without requiring target-category training samples, making it particularly attractive for data-scarce industrial inspection. However, existing ZS-3DAD methods often rely on external auxiliary data to adapt pretrained models to the industrial domain, making their performance sensitive to the distribution of such data. In this paper, we propose PointSimAD, a training-free framework for ZS-3DAD that requires no fine-tuning with external industrial data and directly exploits the intrinsic structure of target point clouds. Specifically, we introduce a structural fingerprint that encodes local geometry, global shape, and spatial distribution into a sample-level descriptor. Based on this structural fingerprint, a structure-aware point grouping module adaptively determines the local structural granularity and partitions the point cloud into local point sets. A frozen 3D encoder then encodes the resulting local point sets into patch-level feature representations. By comparing each patch feature with similar features within the same object, we assess intra-object structural consistency and detect and localize anomalies based on the resulting local inconsistency. 
Extensive experiments on three 3D anomaly detection benchmarks demonstrate the effectiveness of PointSimAD.
\end{abstract}
    \vspace{0.35cm}
  \end{@twocolumnfalse}
]

\section{Introduction}

3D anomaly detection (3DAD) is a key technology for industrial quality inspection and is important for ensuring the safety, functionality, and reliability of products~\citep{bergmann2019mvtec,roth2022towards,bergmann2021mvtec,zhu2025real}. Most unsupervised methods~\citep{chu2023shape,horwitz2023back,zhao2025pointcore,wang2025m3dm,cao2024complementary,li2024towards,bergmann2023anomaly} mainly rely on memory-bank retrieval or reconstruction paradigms, require a large number of training samples, and are difficult to generalize to unseen anomaly types. Zero-shot 3D anomaly detection (ZS-3DAD) performs anomaly detection and localization on unseen 3D objects without using training samples from the target category, thereby alleviating the difficulty of data acquisition in industrial scenarios as well as the generalization problems caused by unknown categories and anomaly patterns.

\begin{figure*}[t]
  \centering
  \begin{subfigure}[t]{0.615\textwidth}
    \centering
    \includegraphics[width=\linewidth]{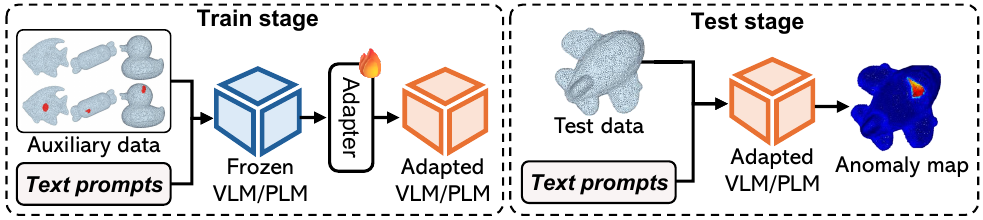}
    \caption{Existing auxiliary-data-assisted approaches.}
    \label{fig:motivation-a}
  \end{subfigure}
  \hfill
  \begin{subfigure}[t]{0.365\textwidth}
    \centering
    \includegraphics[width=\linewidth]{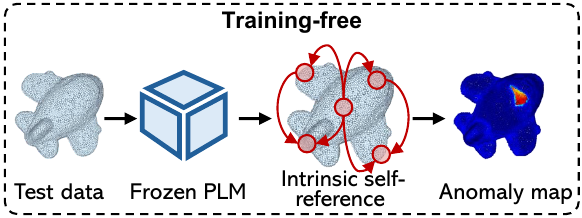}
    \caption{Our proposed training-free approach.}
    \label{fig:motivation-b}
  \end{subfigure}
  \caption{Comparison between auxiliary-data-assisted and training-free paradigms for ZS-3DAD. (a) Existing methods adapt pretrained VLM/PLM using external auxiliary data before inference on target objects. (b) Our training-free method employs a frozen pretrained PLM to extract point-cloud features and performs intrinsic self-reference within each target object, without external industrial data or task-specific fine-tuning.}
  \label{fig:motivation}
\end{figure*}

Existing ZS-3DAD methods can be broadly categorized into approaches based on vision-language model (VLM)~\citep{zhou2024pointad,Deng_2026_CVPR,cheng2025toward,xu2026cogeoad} and point-language model (PLM)~\citep{li2026back}. VLM-based methods render point clouds as two-dimensional images from multiple viewpoints and use a VLM (\textit{e.g.}, CLIP~\citep{radford2021learning}) to perform anomaly detection, whereas PLM-based methods directly use a pretrained PLM (\textit{e.g.}, ULIP~\citep{xue2023ulip,xue2024ulip}) for anomaly detection. Although the two types of methods differ in their input forms and feature spaces, both rely on pretrained models to transfer anomaly detection capabilities to unseen target objects. Since these VLMs and PLMs are primarily pretrained on natural images or general-purpose 3D data, their representations exhibit a clear domain gap with respect to the fine-grained geometric defects and local anomalous structures in industrial point clouds.

To bridge this gap, existing VLM- and PLM-based methods~\citep{zhou2024pointad,Deng_2026_CVPR,cheng2025toward,li2026back} generally need to use external auxiliary data for model adaptation, prompt learning, or anomaly-representation optimization, in order to transfer general representations to the industrial 3DAD scenario, as illustrated in Fig.~\ref{fig:motivation}(a). However, this adaptation process is strongly influenced by the distribution of the auxiliary data. The model can easily become biased toward structures and anomaly patterns similar to those in the auxiliary data, resulting in degraded detection performance when the target object or anomaly pattern differs substantially.

{\color{\iclrrevisioncolor}To address these issues, we propose PointSimAD, a training-free ZS-3DAD framework that detects anomalies directly from target point clouds without external industrial data or task-specific fine-tuning, as shown in Fig.~\ref{fig:motivation}(b). Specifically, we introduce a structural fingerprint that captures local geometry, global shape, and spatial distribution to characterize object-specific structural properties. Based on this fingerprint, the Structure-Aware Point Grouping Module (SAPGM) adaptively selects the grouping granularity to construct local point sets, which are encoded into patch-level features by a frozen 3D encoder. Finally, PointSimAD measures intrinsic structural consistency by comparing each patch with its most similar counterparts within the same object, enabling anomaly detection and localization without external normal references.}

Our main contributions are summarized as follows:

\begin{itemize}
  \item We propose PointSimAD, a training-free and reference-free ZS-3DAD framework that exploits intrinsic structural self-similarity within a single target point cloud, without external reference samples or task-specific training.
  \item We introduce structural fingerprints that encode local geometry, global shape, and spatial distribution into sample-level descriptors, enabling the adaptive determination of object-specific local granularity for structure-aware local point-set partitioning.
  \item We propose an object-intrinsic patch modeling mechanism that encodes local point sets into patch-level features and compares each feature with its most similar intra-object features to characterize local structural consistency, enabling anomaly detection and localization.
  \item We validate the effectiveness of PointSimAD through extensive experiments on three 3D anomaly detection benchmarks.
\end{itemize}

\section{Related Work}

\subsection{Local Structural Modeling for Point Clouds}
Point clouds are irregular and unordered, making local geometric structure modeling challenging. Early methods~\citep{johnson1999using,hanocka2019meshcnn,masci2015geodesic,maturana2015voxnet,wu20153d} typically transform point clouds into voxel grids or meshes, or use handcrafted geometric descriptors to encode local shape information. PointNet~\citep{qi2017pointnet} directly extracts point-wise features using shared MLPs and symmetric aggregation, while PointNet++~\citep{qi2017pointnet++} captures hierarchical local structures through sampling, neighborhood grouping, and multi-scale aggregation. DGCNN~\citep{wang2019dynamic} explicitly models point relations with dynamically constructed graphs, and Point Transformer~\citep{zhao2021point} employs attention mechanisms to aggregate neighboring features. More recent approaches, such as Point-BERT~\citep{yu2022point} and Point-MAE~\citep{pang2022masked}, learn transferable point-cloud representations from local patches through masked modeling, while Point Transformer V3~\citep{wu2024ptv3} improves the efficiency and receptive field of point-cloud encoding.

\subsection{Zero-shot 3D Anomaly Detection}
Zero-shot 3D anomaly detection aims to identify and localize anomalies in unseen object categories without using target-category training samples. Existing methods mainly exploit pretrained multimodal models and can be broadly divided into VLM-based and PLM-based approaches, while some point-cloud-native methods rely on auxiliary data for transferable representation learning. VLM-based methods, such as MVP-PCLIP~\citep{cheng2025toward}, PointAD~\citep{zhou2024pointad}, GS-CLIP~\citep{Deng_2026_CVPR} and CoGeoAD~\citep{xu2026cogeoad}, typically project point clouds into multi-view depth or RGB images and leverage CLIP-based visual and textual representations for anomaly detection. PLM-based methods were first explored by BTP~\citep{li2026back}, which directly extracts point-cloud features from a pretrained PLM and aligns patch-level representations with textual anomaly semantics. In addition, 3DzAL~\citep{wang2025towards} learns transferable point-cloud representations by generating pseudo anomalies from task-irrelevant data and performing patch-level contrastive learning. Although these methods avoid target-category training, they generally depend on external semantic knowledge, auxiliary data, prompt learning, or task-specific representation training.

\section{Method}

\subsection{Overview}

\begin{figure*}[t]
    \centering
    \includegraphics[width=\textwidth]{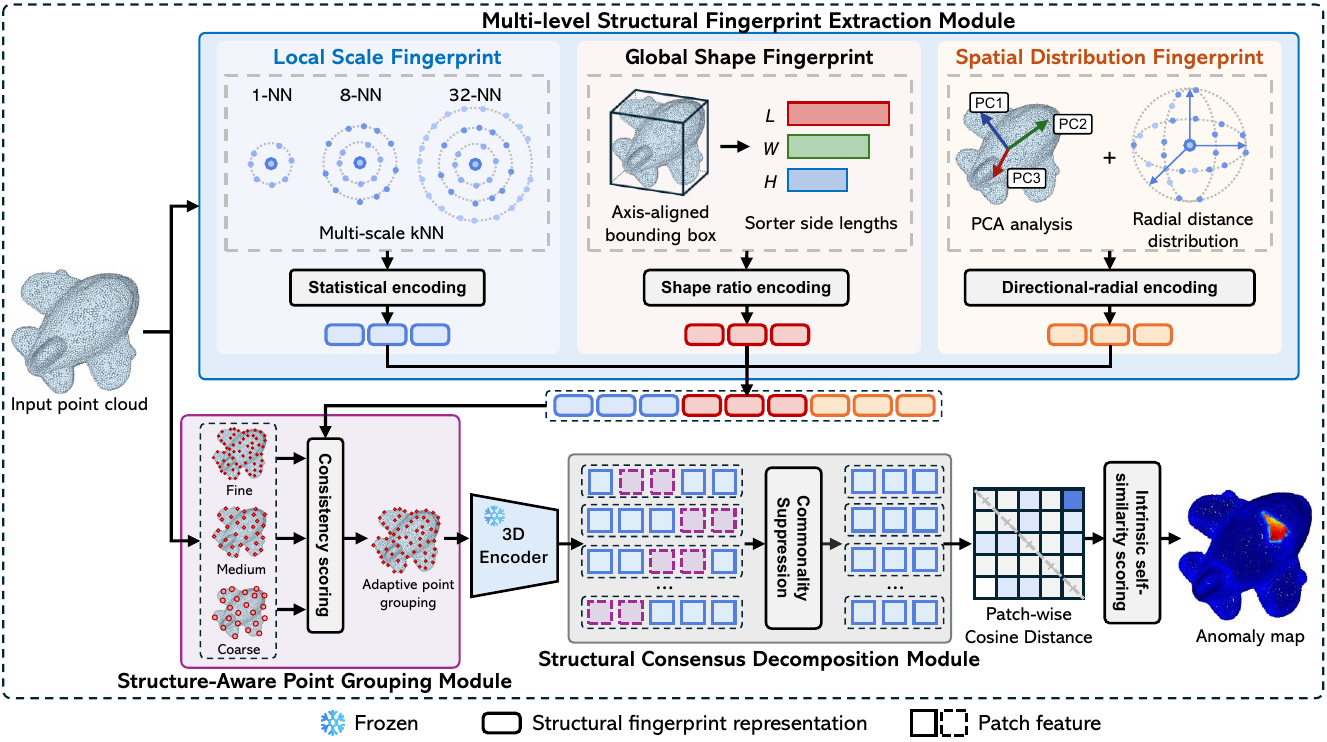}
    \caption{Overview of PointSimAD. MSFEM extracts multi-level structural fingerprints, SAPGM selects an object-adaptive grouping scale, and a frozen 3D encoder produces patch-level features. SCDM suppresses common structural components, followed by intrinsic self-similarity scoring for anomaly detection and localization.}
    \label{fig:overview}
\end{figure*}

In this paper, we propose PointSimAD, a training-free and reference-free framework for zero-shot 3D anomaly detection that exploits the intrinsic structural self-similarity within a single target point cloud. As illustrated in Fig.~\ref{fig:overview}, PointSimAD first extracts a sample-level structural fingerprint from three complementary aspects, including local scale, global shape, and spatial distribution. The resulting structural fingerprint, together with the input point cloud, is fed into the Structure-Aware Point Grouping Module (SAPGM), which evaluates structural consistency across candidate granularities and determines an object-adaptive grouping granularity. A frozen 3D encoder then maps the resulting local point sets into patch-level features. To separate patch-specific variations from the shared structural content of the object, the Structural Consensus Decomposition Module suppresses the common components among patch features. Patch-wise cosine distances are subsequently computed on the decomposed features, and each patch is scored according to its average distance to the $k$ most similar counterparts within the same object, yielding an intrinsic self-similarity anomaly score. Finally, these scores are propagated to the original points to produce the anomaly map, while their aggregation provides the object-level anomaly score. The entire pipeline operates without external industrial data, target-category normal references, or task-specific fine-tuning.

\subsection{Structure-Aware Point Grouping}
\label{sec:sapg}

Point clouds from different objects may exhibit substantial variations in sampling density, geometric proportions, and spatial distributions. Consequently, a fixed grouping configuration can correspond to different effective receptive fields across objects, resulting in inconsistent characterization of local structures. To address this issue without introducing additional training, we propose the Structure-Aware Point Grouping Module (SAPGM), which characterizes the intrinsic geometry of each input point cloud and selects an object-adaptive grouping scale through deterministic structural consistency evaluation.

\noindent{\textbf{Multi-level Structural Fingerprint Extraction.}}
Given an input point cloud $\mathbf{X}=\{\mathbf{x}_i\}_{i=1}^{N}$, we construct a compact structural fingerprint

\begin{equation}
    \label{eq:structural_fingerprint}
    \mathbf{s}^{o}=\Psi(\mathbf{X}_{\mathrm{fp}})
    =[\mathbf{s}_{\mathrm{local}},\mathbf{s}_{\mathrm{shape}},\mathbf{s}_{\mathrm{dist}}]^{\top}
    \in\mathbb{R}^{12},
\end{equation}

where $\mathbf{X}_{\mathrm{fp}}$ is a centered and unit-scale coordinate subset. The fingerprint contains three complementary groups: local-scale statistics describing sampling density and neighborhood support, global-shape statistics based on bounding-box and PCA geometry, and a spatial-distribution statistic describing radial variation. Their dimensions are $7$, $4$, and $1$, respectively. All components are lower-bounded by a small positive constant before logarithmic comparison.
\begin{equation}
\label{eq:structural_fingerprint_components}
\begin{aligned}
\mathbf{s}_{\mathrm{local}}&=\Psi_{\mathrm{local}}(\mathbf{X}_{\mathrm{fp}})\in\mathbb{R}^{7},\\
\mathbf{s}_{\mathrm{shape}}&=\Psi_{\mathrm{shape}}(\mathbf{X}_{\mathrm{fp}})\in\mathbb{R}^{4},\\
\mathbf{s}_{\mathrm{dist}}&=\Psi_{\mathrm{dist}}(\mathbf{X}_{\mathrm{fp}})\in\mathbb{R}^{1}.
\end{aligned}
\end{equation}
All three mappings are deterministic and use only point coordinates; no ULIP features, anomaly scores, or labels are involved in fingerprint construction.

\noindent{\textbf{Structure-Aware Configuration Selection.}}
{\color{\iclrrevisioncolor}We consider a predefined set of candidate grouping configurations
$\mathcal{C}$, where each configuration $c=(p_c,g_c)$ specifies the
number of patch centers and the neighborhood size. Given the normalized
routing point set $X_{\mathrm{fp}}$, FPS first generates a shared
sequence of centers corresponding to the maximum candidate patch count.
Each candidate uses the first $p_c$ centers to construct its
configuration-specific structural response:}

\begin{equation}
    \color{\iclrrevisioncolor}
    \mathbf{s}^{c}
    = \Phi(X_{\mathrm{fp}};c)
    = [\mathbf{s}_{\mathrm{local}}^{c},
       \mathbf{s}_{\mathrm{shape}}^{c},
       \mathbf{s}_{\mathrm{dist}}^{c}]^{\top}
    \in \mathbb{R}^{12}.
    \label{eq:candidate_fingerprint}
\end{equation}

{\color{\iclrrevisioncolor}The candidate response comprises seven local-scale, four global-shape,
and one spatial-distribution statistics. Specifically, the local-scale
statistics characterize the geometric relationships among FPS centers
and their neighborhood support. Let $u_i$ denote the nearest-neighbor
distance between centers, $v_i$ the distance to the $k_r$-th neighboring
center, and $r_i$ the support radius obtained by querying the $g_c$
nearest points in $X_{\mathrm{fp}}$. Their distributions are summarized
using median, standard deviation, and percentile-based statistics.
The global-shape statistics capture bounding-box proportions and
normalized PCA eigenvalues of the candidate center set, while the
spatial-distribution statistic measures the dispersion of neighborhood
support radii. These components preserve the dimensional organization
of the original fingerprint while reflecting the geometric properties
induced by each candidate configuration.}

{\color{\iclrrevisioncolor}We select the configuration that minimizes the logarithmic structural
consistency cost:
}

\begin{equation}
    \color{\iclrrevisioncolor}
    \mathcal{L}_{\mathrm{sc}}(c)
    = \sum_{d=1}^{D}
    w_d \left(
    \log \frac{s_d^{c}}{s_d^{o}}
    \right)^2,
    \qquad
    c^{*} = \arg\min_{c\in\mathcal{C}}
    \mathcal{L}_{\mathrm{sc}}(c),
    \label{eq:structural_consistency}
\end{equation}

{\color{\iclrrevisioncolor}where $D=12$ and $w_d=1/12$ for all dimensions. A small positive
constant is used to clamp fingerprint components before logarithmic
comparison for numerical stability. A lower consistency cost indicates
better agreement between the candidate-induced geometric statistics
and the intrinsic structural properties of the input point cloud.
This selection process is training-free and requires no anomaly labels.}

{\color{\iclrrevisioncolor}Finally, given the selected configuration
$c^{*}=(p^{*},g^{*})$, we perform FPS on $X_{16K}$ to obtain
$p^{*}$ patch centers and construct local groups containing
$g^{*}$ neighboring points using kNN. These groups are subsequently
fed into the frozen 3D encoder for patch-level feature extraction.}

\subsection{Intrinsic Self-Similarity Modeling}
\label{sec:scd}

After structure-aware grouping, each local point group is independently fed into the frozen 3D encoder to obtain patch-level representations $\mathbf{F}=[\mathbf{f}_1,\ldots,\mathbf{f}_p]^{\top}\in\mathbb{R}^{p\times d}$. Instead of relying on external normal samples, we exploit the structural redundancy within the test object itself to establish intrinsic references for anomaly detection. Specifically, we first suppress the common representation shared across local regions and then measure the remaining patch-wise self-similarity to identify structurally inconsistent regions.

\noindent{\textbf{Structural Consensus Decomposition.}} Patch representations from the same object generally contain a substantial amount of common information corresponding to its dominant structural characteristics, which may obscure subtle local deviations. We therefore estimate an object-level structural consensus using the feature-wise median,
\begin{equation}
    \mathbf{m}
    =
    \operatorname{median}_{i=1,\ldots,p}
    (\mathbf{f}_i),
    \qquad
    \tilde{\mathbf{f}}_i
    =
    \mathbf{f}_i-\mathbf{m}.
\end{equation}
This operation decomposes each patch representation into a shared object-level component and a local residual. Compared with directly using the original features, suppressing the common component emphasizes relative structural differences among local regions. Moreover, the median provides a robust estimate of the dominant representation and is less sensitive to a small number of potentially anomalous patches.

\noindent{\textbf{Intrinsic Self-Similarity Scoring.}} A normal local structure does not necessarily resemble all other regions of an object, but it is expected to find structurally similar counterparts within the same object. In contrast, an anomalous region is less likely to be supported by such intrinsic structural repetitions. Based on this observation, we compute the pairwise cosine distance between the residual patch features as
\begin{equation}
    d_{ij}
    =
    1-
    \frac{
    \tilde{\mathbf{f}}_i^{\top}\tilde{\mathbf{f}}_j
    }{
    \|\tilde{\mathbf{f}}_i\|_2
    \|\tilde{\mathbf{f}}_j\|_2
    }.
\end{equation}
For each patch $i$, we select its $k$ nearest counterparts with the smallest feature distances and define its anomaly score as the average distance to these intrinsic references,
\begin{equation}
    r_i
    =
    \frac{1}{k}
    \sum_{j\in\mathcal{N}_k(i)}
    d_{ij},
\end{equation}
where $\mathcal{N}_k(i)$ denotes the $k$ most similar patches excluding itself. A larger $r_i$ indicates that the corresponding local region is difficult to explain by other structures within the same object and is therefore more likely to be anomalous.

Finally, the patch-level scores are spatially propagated to the original point cloud through distance-weighted interpolation to obtain the point-level anomaly map. For object-level detection, we average the highest-scoring $10\%$ of patch responses, allowing localized structural inconsistencies to dominate the final anomaly score.

\subsection{Anomaly Scoring and Localization}
\label{sec:scoring}

The patch-level anomaly responses are further converted into point-level and object-level predictions. For anomaly localization, we spatially propagate patch scores from their corresponding centers to the original point cloud using distance-aware interpolation, producing a dense point-level anomaly map. For object-level detection, high-response patches are aggregated to emphasize localized structural inconsistencies while suppressing the influence of predominantly normal regions. Detailed normalization, interpolation, and aggregation settings are provided in Sec.~\ref{sec:implementation}.

\section{Experiments}

\subsection{Datasets and Evaluation Metrics}

\noindent{\textbf{Real3D-AD.}} The Real3D-AD~\citep{liu2023real3d} dataset is a real-world industrial 3D anomaly detection dataset covering 12 object categories, with 1,254 samples including normal and defective instances.

\noindent{\textbf{Anomaly-ShapeNet.}} The Anomaly-ShapeNet~\citep{li2024towards} dataset is a synthetic 3D anomaly detection dataset constructed from ShapeNetCoreV2~\citep{chang2015shapenet}, covering 40 categories, with more than 1,600 samples including both normal and defective instances.

\noindent{\textbf{MulSen-AD.}} The MulSen-AD~\citep{li2025multi} dataset is a high-resolution industrial anomaly detection dataset collected in a multi-sensor inspection scenario. In our experiments, we use its point-cloud modality only and do not use RGB or other sensor modalities to construct anomaly scores.

\noindent{\textbf{Evaluation Metrics.}} We evaluate both object-level detection and point-level localization. For object-level detection, we report Object-AUROC (O-AUROC) and Object-AP, which measure the ranking quality and average precision of the scalar anomaly score obtained by aggregating patch responses. For point-level localization, we report Point-AUROC (P-AUROC), which evaluates the ranking quality of the spatially propagated anomaly map against the point-wise anomaly mask.

\subsection{Implementation Details}
\label{sec:implementation}

{\color{\iclrrevisioncolor}Each input point cloud is first downsampled to 16,384 points using farthest point sampling (FPS). For structure-aware grouping, we construct a 12-dimensional structural fingerprint, consisting of seven local-scale statistics, four global-shape statistics, and one spatial-distribution statistic, as defined in Sec.~\ref{sec:sapg}. The fingerprint is computed from a centered and unit-scale coordinate subset containing at most 4,096 points. Based on structural consistency evaluation, SAPGM adaptively selects among three predefined grouping configurations: Coarse ((p,g)=(512,64)), Medium ((1024,64)), and Fine ((p,g)=(2048,64)), where (p) denotes the number of patch centers and (g) denotes the number of neighboring points.}

{\color{\iclrrevisioncolor}We employ the frozen point-cloud branch of ULIP-2 PointBERT as the feature extractor. Following prior observations that shallow features better preserve fine-grained local geometry, we extract 384-dimensional patch representations from the intermediate L2 layer. The extracted patch features are median-centered, and anomaly scores are computed using cosine distances to the four most similar patches within the same object. The object-level anomaly score is obtained by averaging the highest-scoring 10\% of patches, while point-level anomaly scores are generated through Gaussian-weighted interpolation from the eight nearest patch centers. All experiments are conducted on an NVIDIA RTX 6000 Ada GPU.}

\subsection{Main Results}

In this section, we evaluate PointSimAD on the Real3D-AD~\citep{liu2023real3d}, Anomaly-ShapeNet~\citep{li2024towards}, and MulSen-AD~\citep{li2025multi} datasets. We compare it with representative unsupervised methods, including BTF~\citep{horwitz2023back}, M3DM~\citep{wang2023multimodal}, PatchCore~\citep{roth2022towards}, Reg3DAD~\citep{liu2023real3d}, R3DAD~\citep{zhou2024r3d}, and IMR~\citep{li2024towards}, as well as VLM-based zero-shot methods, including PointCLIPV2~\citep{zhu2023pointclip}, MVP-PCLIP~\citep{cheng2025toward}, AnomalyCLIP~\citep{zhou2024anomalyclip}, PointAD~\citep{zhou2024pointad}, and GS-CLIP~\citep{Deng_2026_CVPR}. We also include the PLM-based zero-shot method BTP~\citep{li2026back}.

\begin{table*}[t]
\centering
\caption{Quantitative comparison with state-of-the-art methods on Real3D-AD, Anomaly-ShapeNet, and MulSen-AD. Methods are organized by type as unsupervised, VLM-based ZS, PLM-based ZS, and training-free ZS. Within the zero-shot category, the best results are highlighted in \textbf{bold}, and the second-best results are \underline{underlined}. ``--'' indicates that the corresponding result is not available under the same benchmark or metric protocol. Results marked with $^{*}$ were reproduced using the official implementation.}
\renewcommand{\arraystretch}{1.05}
\label{tab:all_results}
\setlength{\tabcolsep}{3.5pt}
\scriptsize
\begin{adjustbox}{width=1\textwidth}
\begin{tabular}{llccccccccc}
\toprule
\multirow{2}{*}{\textbf{Paradigm}} & \multirow{2}{*}{\textbf{Method}} & \multirow{2}{*}{\textbf{Venue}} & \multicolumn{3}{c}{\textbf{Real3D-AD}} & \multicolumn{3}{c}{\textbf{Anomaly-ShapeNet}} & \multicolumn{2}{c}{\textbf{MulSen-AD}} \\
\cmidrule(lr){4-6} \cmidrule(lr){7-9} \cmidrule(lr){10-11}
& & & O-AUROC & O-AP & P-AUROC & O-AUROC & O-AP & P-AUROC & O-AUROC & P-AUROC \\
\midrule
\multirow{9}{*}{Unsupervised} & BTF \citep{horwitz2023back} & CVPR'23 & 51.0 & 61.0 & 51.9 & 51.0 & 58.3 & 51.0 & 71.1 & 57.1 \\
& M3DM\textsubscript{MAE} \citep{wang2023multimodal} & CVPR'23 & 54.6 & 54.7 & 59.8 & 55.1 & 62.0 & 65.1 & 62.8 & 58.7 \\
& M3DM\textsubscript{BERT} \citep{wang2023multimodal} & CVPR'23 & 56.4 & 55.4 & 57.9 & 55.5 & 62.0 & 63.3 & 70.5 & 61.1 \\
& PatchCore\textsubscript{MAE} \citep{roth2022towards} & CVPR'22 & 50.5 & 60.2 & 55.1 & 54.7 & 61.8 & 64.5 & 84.0 & 60.5 \\
& PatchCore\textsubscript{BERT} \citep{roth2022towards} & CVPR'22 & 54.7 & 56.4 & 61.4 & 56.7 & 63.3 & 64.8 & -- & -- \\
& Reg3DAD \citep{liu2023real3d} & NeurIPS'23 & 69.0 & 70.9 & 69.5 & 52.7 & 60.4 & 63.2 & 74.9 & 64.1 \\
& R3DAD \citep{zhou2024r3d} & ECCV'24 & 73.4 & -- & -- & 74.9 & -- & -- & 68.2 & 53.5 \\
& IMR \citep{li2024towards} & CVPR'24 & 72.5 & -- & -- & 65.9 & -- & 65.0 & 60.1 & 46.7 \\
\midrule
\multirow{5}{*}{VLM-based ZS} & PointCLIPV2 \citep{zhu2023pointclip} & ICCV'23 & 53.1 & 58.1 & 52.9 & -- & -- & -- & -- & -- \\
& MVP-PCLIP \citep{cheng2025toward} & T-SMC'25 & 74.9 & 75.3 & 75.9 & 78.7 & 83.8 & 70.4 & -- & -- \\
& AnomalyCLIP \citep{zhou2024anomalyclip} & ICLR'24 & 55.2 & 57.1 & 50.3 & -- & -- & -- & -- & -- \\
& PointAD$^{*}$ \citep{zhou2024pointad} & NeurIPS'24 & 74.8 & 76.9 & 73.5 & \underline{82.6} & \underline{85.6} & 74.1 & 64.6 & 60.5 \\
& GS-CLIP$^{*}$~\citep{Deng_2026_CVPR} & CVPR'26 & \underline{76.4} & \underline{77.7} & 76.3 & \textbf{84.1} & \textbf{86.8} & 75.2 & 57.3 & 62.9 \\
\midrule
PLM-based ZS & BTP~\citep{li2026back} & CVPR'26 & 61.4 & 65.1 & \underline{84.5} & 65.2 & 71.4 & \underline{87.3} & \textbf{74.5} & \underline{74.5} \\
\midrule
\rowcolor{gray!10}
Training-free ZS & PointSimAD (Ours) & -- & \textbf{78.7} & \textbf{79.7} & \textbf{85.9} & 79.3 & 84.4 & \textbf{88.6} & \underline{69.7} & \textbf{81.5} \\
\bottomrule
\end{tabular}
\end{adjustbox}
\end{table*}

On Real3D-AD, PointSimAD achieves 78.7\% O-AUROC, 79.7\% O-AP, and 85.9\% P-AUROC, the best results among all compared methods. It exceeds the strongest zero-shot baselines by 2.3, 2.0, and 1.4 percentage points, respectively, and surpasses R3DAD by 5.3 percentage points in O-AUROC. On Anomaly-ShapeNet, PointSimAD obtains 79.3\% O-AUROC, 84.4\% O-AP, and 88.6\% P-AUROC. GS-CLIP remains stronger at the object level (84.1\% O-AUROC and 86.8\% O-AP), whereas PointSimAD achieves the best P-AUROC, exceeding BTP and GS-CLIP by 1.3 and 13.4 percentage points, respectively. On MulSen-AD, PointSimAD reaches 69.7\% O-AUROC and 81.5\% P-AUROC. Although BTP obtains a higher O-AUROC of 74.5\%, PointSimAD improves the P-AUROC by 7.0 percentage points and exceeds GS-CLIP by 18.6 percentage points. Across the three datasets, PointSimAD leads in P-AUROC. On Real3D-AD, it also leads in both object-level metrics.

\begin{figure}[!htbp]
\centering
\includegraphics[width=0.90\linewidth]{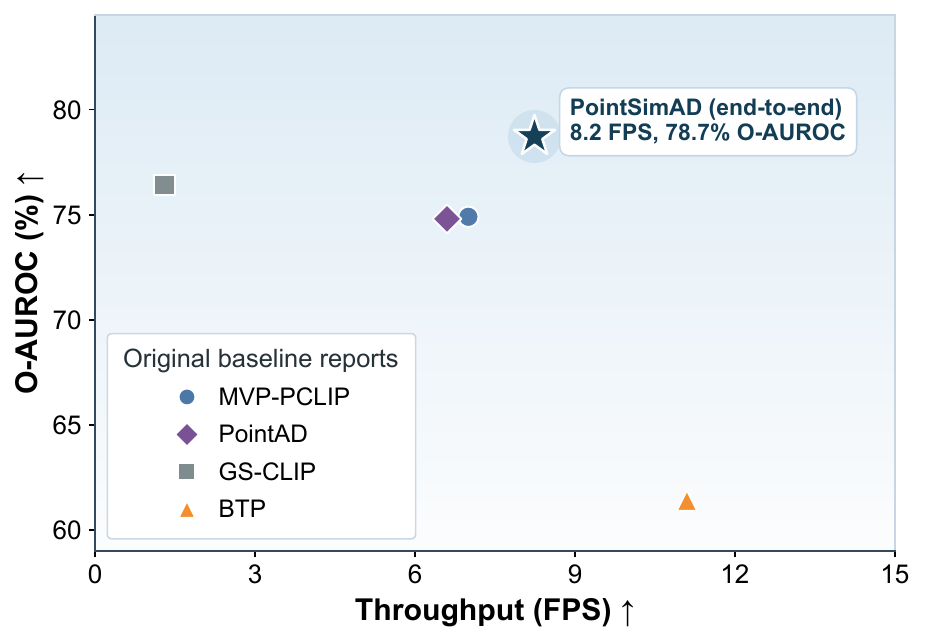}
\caption{Efficiency--accuracy comparison on Real3D-AD. PointSimAD uses end-to-end timing. The baselines retain their original timing definitions.}
\label{fig:efficiency}
\end{figure}

On Real3D-AD, PointSimAD has the lowest reported peak GPU memory (959.7~MB) among the methods in Table~\ref{tab:efficiency}. Its estimated cost of 416.0~GFLOPs per object is lower than those of the three VLM-based baselines and higher than that of BTP. PointSimAD reaches 8.2~FPS in end-to-end timing that excludes initial downsampling. Figure~\ref{fig:efficiency} plots the reported throughput against O-AUROC.

\begin{table}[!htbp]
\centering
\caption{Comparison of computational efficiency on Real3D-AD. Bold marks the best reported value in each column. Throughput follows each method's timing protocol.}
\label{tab:efficiency}
\renewcommand{\arraystretch}{1.05}
\setlength{\tabcolsep}{0.8pt}
\scriptsize
\begin{tabular}{@{}lccc@{}}
\toprule
\multicolumn{1}{l}{\multirow{2}{*}{\textbf{Method}}}
& \multicolumn{1}{c}{\textbf{Peak GPU}}
& \multirow{2}{*}{\textbf{GFLOPs} $\downarrow$}
& \multirow{2}{*}{\textbf{FPS} $\uparrow$} \\
& \multicolumn{1}{c}{\textbf{memory (MB)} $\downarrow$} & & \\
\midrule
MVP-PCLIP~\citep{cheng2025toward} & 3,856 & 2,036.9 & 7.0 \\
PointAD~\citep{zhou2024pointad} & 3,288 & 3,851.7 & 6.6 \\
GS-CLIP~\citep{Deng_2026_CVPR} & 4,682 & 7,730.8 & 1.3 \\
BTP~\citep{li2026back} & 10,540 & \textbf{52.5} & \textbf{11.1} \\
\midrule
\rowcolor{gray!10}
PointSimAD & \textbf{959.7} & 416.0 & 8.2 \\
\bottomrule
\end{tabular}
\end{table}

\begin{figure}[!htbp]
\centering
\includegraphics[width=\columnwidth]{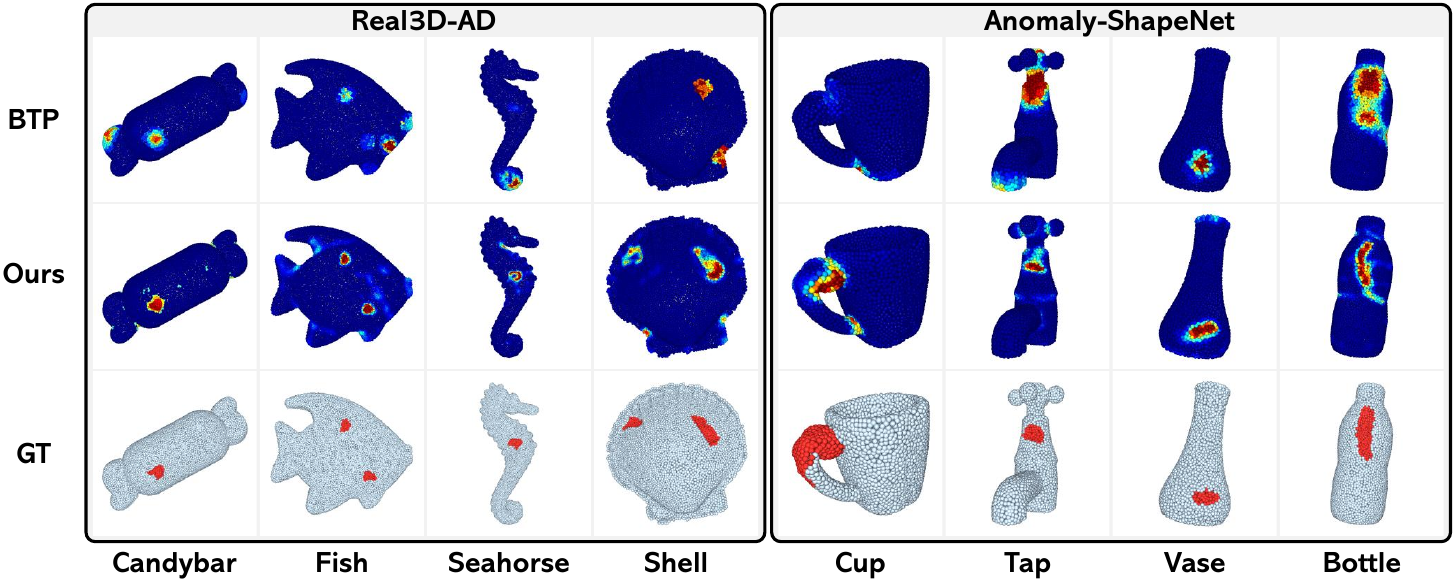}
\caption{Qualitative anomaly localization results.}
\label{fig:anomaly_visual}
\end{figure}

{\color{\iclrrevisioncolor}As shown in Fig.~\ref{fig:anomaly_visual}, PointSimAD produces more concentrated anomaly responses across different categories on Real3D-AD and Anomaly-ShapeNet. Compared with BTP, our method better aligns high-response regions with ground-truth defects while reducing scattered activations on normal structures. This improved localization is particularly beneficial for small or subtle geometric defects, further demonstrating the effectiveness of intrinsic self-similarity for fine-grained anomaly localization.}

\subsection{Ablation Study}

We analyze the impact of each module and various hyper parameters through a series of ablations.

\noindent{\textbf{Effectiveness of Key Components.}}
{\color{\iclrrevisioncolor}We evaluate the contributions of SAPGM and SCDM through component ablations in Table~\ref{tab:ablation}. Variants without SAPGM use the default PointBERT grouping $(p,g)=(384,32)$, while those with SAPGM adaptively select among $(512,64)$, $(1024,64)$, and $(2048,64)$. On Real3D-AD, SAPGM and SCDM individually improve O-AUROC from 64.2\% to 71.8\% and 75.0\%, respectively, while their combination achieves 78.7\% O-AUROC and 85.9\% P-AUROC. Similar improvements are observed on Anomaly-ShapeNet, where the full model achieves 79.3\% O-AUROC and 88.6\% P-AUROC. These results demonstrate the complementary benefits of adaptive grouping and structural consensus decomposition.}

\begin{table}[!htbp]
\centering
\caption{Ablation study of the main components of PointSimAD.}
\label{tab:ablation}
\renewcommand{\arraystretch}{1.05}
\setlength{\tabcolsep}{1.3pt}
\scriptsize
\resizebox{\linewidth}{!}{%
\begin{tabular}{@{}lcc|cc|cc@{}}
\toprule
\multirow{2}{*}{\textbf{Variant}}
& \multirow{2}{*}{\textbf{SAPGM}}
& \multirow{2}{*}{\textbf{SCDM}}
& \multicolumn{2}{c|}{\textbf{Real3D-AD}}
& \multicolumn{2}{c}{\textbf{Anomaly-ShapeNet}} \\
& &
& O-AUROC & P-AUROC
& O-AUROC & P-AUROC \\
\midrule
Baseline
&  &
& 64.2 & 78.6
& 63.2 & 82.7 \\

+SAPGM
& $\checkmark$ &
& 71.8 & 83.7
& 68.9 & 83.1 \\

+SCDM
&  & $\checkmark$
& 75.0 & 83.8
& 74.7 & 87.4 \\

Full
& $\checkmark$ & $\checkmark$
& \textbf{78.7} & \textbf{85.9}
& \textbf{79.3} & \textbf{88.6} \\
\bottomrule
\end{tabular}%
}
\end{table}

\noindent{\textbf{Effect of Intrinsic Reference Strategy.}}
We further investigate how the selection of intra-object references affects anomaly detection. As shown in Table~\ref{tab:reference_strategy}, directly averaging the distances to all other patches yields only 52.82\%/49.55\% O-AUROC/P-AUROC on Real3D-AD, while randomly selecting $k$ reference patches further degrades the object-level performance to 40.83\%. Similar trends are observed on Anomaly-ShapeNet. In contrast, selecting the top-$k$ most similar patches as intrinsic references substantially improves the performance to 78.7\%/85.9\% on Real3D-AD and 79.3\%/88.6\% on Anomaly-ShapeNet. These results indicate that effective intra-object self-reference should be established among structurally similar local regions rather than arbitrary patches, supporting our assumption that normal local structures can be explained by their most similar counterparts within the same object.

\begin{table}[!htbp]
\centering
\caption{Ablation study of different intrinsic reference strategies.}
\label{tab:reference_strategy}
\renewcommand{\arraystretch}{1.05}
\setlength{\tabcolsep}{1.3pt}
\scriptsize
\resizebox{\linewidth}{!}{%
\begin{tabular}{@{}l|cc|cc@{}}
\toprule
\multirow{2}{*}{\textbf{Reference Strategy}}
& \multicolumn{2}{c|}{\textbf{Real3D-AD}}
& \multicolumn{2}{c}{\textbf{Anomaly-ShapeNet}} \\
& O-AUROC & P-AUROC
& O-AUROC & P-AUROC \\
\midrule
All patches
& 52.8 & 49.6
& 51.3 & 46.3 \\

Random-$k$
& 40.8 & 50.1
& 46.6 & 49.5 \\

Top-$k$ similar (Ours)
& \textbf{78.7} & \textbf{85.9}
& \textbf{79.3} & \textbf{88.6} \\
\bottomrule
\end{tabular}%
}
\end{table}

\begin{figure}[!htbp]
\centering
\includegraphics[width=\columnwidth]{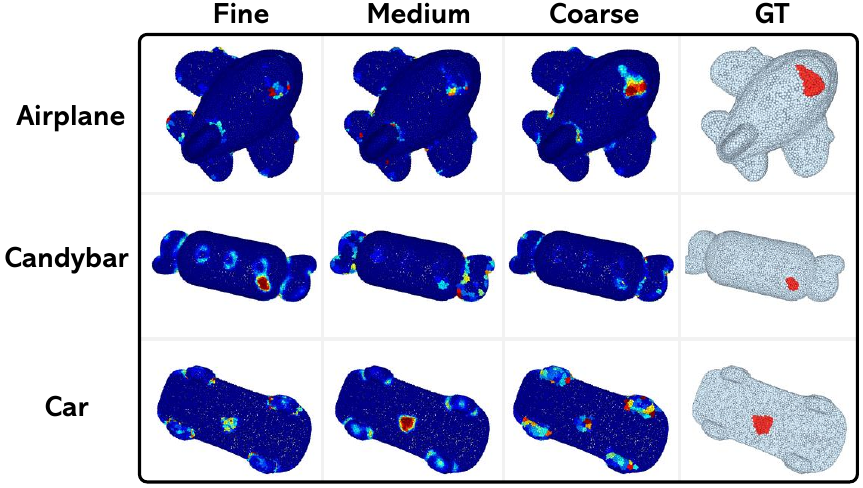}
\caption{Visualization of grouping configurations.}
\label{fig:ablation_visual}
\end{figure}

\noindent{\textbf{Effect of Structure-Adaptive Grouping.}} As shown in Table~\ref{tab:grouping_strategy}, the fine, medium, and coarse configurations correspond to $(p,g)=(2048,64)$, $(1024,64)$, and $(512,64)$, respectively, and exhibit noticeable performance differences. Among the fixed strategies, the coarse configuration achieves the highest O-AUROC on both datasets, reaching 79.1\% on Real3D-AD and 78.7\% on Anomaly-ShapeNet, and the highest fixed-scale P-AUROC comes from Fixed-Medium on Real3D-AD (85.8\%) and Fixed-Default on Anomaly-ShapeNet (87.4\%). SAPGM achieves the highest P-AUROC on both datasets (85.9\% and 88.6\%) and the highest O-AUROC on Anomaly-ShapeNet (79.3\%). On Real3D-AD, SAPGM reaches 78.7\% O-AUROC, compared with 79.1\% for Fixed-Coarse. As illustrated in Fig.~\ref{fig:ablation_visual}, different object categories favor different grouping configurations, demonstrating the benefit of object-adaptive grouping.

\begin{table}[!htbp]
\centering
\caption{Comparison between fixed and structure-adaptive grouping strategies.}
\label{tab:grouping_strategy}
\renewcommand{\arraystretch}{1.05}
\setlength{\tabcolsep}{1.3pt}
\scriptsize
\begin{tabular}{@{}l|cc|cc@{}}
\toprule
\multirow{2}{*}{\textbf{Grouping Strategy}}
& \multicolumn{2}{c|}{\textbf{Real3D-AD}}
& \multicolumn{2}{c}{\textbf{Anomaly-ShapeNet}} \\
& O-AUROC & P-AUROC
& O-AUROC & P-AUROC \\
\midrule
{\color{\iclrrevisioncolor}Fixed-Default $(384,32)$}
& {\color{\iclrrevisioncolor}75.0} & {\color{\iclrrevisioncolor}83.8}
& {\color{\iclrrevisioncolor}74.7} & {\color{\iclrrevisioncolor}87.4} \\

{\color{\iclrrevisioncolor}Fixed-Fine $(2048,64)$}
& 76.5 & 82.1
& 72.3 & 84.6 \\

{\color{\iclrrevisioncolor}Fixed-Medium $(1024,64)$}
& 78.0 & 85.8
& 76.0 & 86.3 \\

{\color{\iclrrevisioncolor}Fixed-Coarse $(512,64)$}
& \textbf{79.1} & 84.4
& 78.7 & 85.4 \\

SAPGM
& 78.7 & \textbf{85.9}
& \textbf{79.3} & \textbf{88.6} \\
\bottomrule
\end{tabular}%
\end{table}

\begin{figure}[!htbp]
  \centering
  \includegraphics[width=0.93\linewidth]{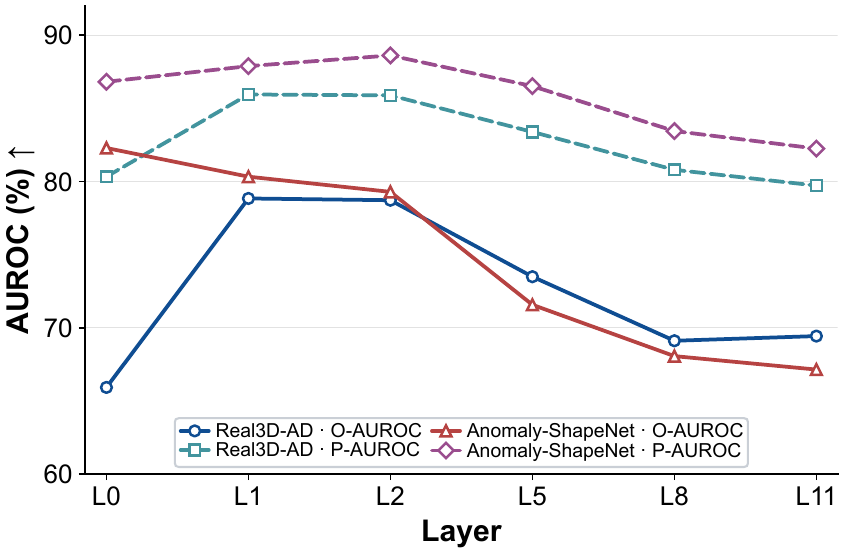}
  \caption{Layer-wise O-/P-AUROC on Real3D-AD and Anomaly-ShapeNet.}
  \label{fig:layer_ablation_line}
\end{figure}

\noindent{\textbf{Effect of Feature Extraction Layer.}}
We investigate the influence of feature depth by extracting representations from different layers of the frozen ULIP-2 PointBERT encoder. As shown in Fig.~\ref{fig:layer_ablation_line}, shallow features generally outperform deeper representations. L1 achieves the highest O-AUROC and P-AUROC on Real3D-AD, while L2 achieves the highest P-AUROC on Anomaly-ShapeNet. Performance declines from L2 to L11, especially at the object level, suggesting that deeper features emphasize semantic abstraction at the expense of fine-grained geometric details. We therefore adopt L2 as the default feature extraction layer.

\subsection{Extension to One-Shot Normal Reference}
In practical industrial scenarios, zero-shot inference should not be treated as a strict constraint when limited normal data are available. We therefore extend PointSimAD to a one-shot setting by introducing a single normal sample as an additional reference, while preserving the training-free nature of the framework without any model training or fine-tuning. This provides a simple transition from fully reference-free inference to scenarios with limited normal data. As shown in Table~\ref{tab:one_shot}, the one-shot extension consistently improves performance on both datasets. On Real3D-AD, O-AUROC and P-AUROC increase by 1.7 and 2.7 percentage points, respectively, while corresponding gains of 1.0 and 1.6 points are observed on Anomaly-ShapeNet. The larger improvements in point-level localization indicate that even a single normal reference can provide useful complementary structural information for identifying subtle local deviations. This further demonstrates the adaptability of PointSimAD to different levels of normal-data availability.

\begin{table}[!htbp]
\centering
\caption{Performance of the one-shot extension of PointSimAD.}
\label{tab:one_shot}
\renewcommand{\arraystretch}{1.05}
\setlength{\tabcolsep}{1.3pt}
\scriptsize
\begin{tabular}{@{}llcc@{}}
\toprule
\textbf{Dataset} & \textbf{Setting} & \textbf{O-AUROC} & \textbf{P-AUROC} \\
\midrule
\multirow{2}{*}{Real3D-AD}
& Zero-shot & 78.7 & 85.9 \\
& One-shot & \textbf{80.4 (+1.7)} & \textbf{88.6 (+2.7)} \\
\midrule
\multirow{2}{*}{Anomaly-ShapeNet}
& Zero-shot & 79.3 & 88.6 \\
& One-shot & \textbf{80.3 (+1.0)} & \textbf{90.2 (+1.6)} \\
\bottomrule
\end{tabular}
\end{table}

\section{Conclusion}
In this paper, we address ZS-3DAD under a training-free and reference-free setting. We propose PointSimAD, which exploits intrinsic structural self-similarity within each target point cloud without external industrial data or task-specific fine-tuning. Specifically, SAPGM adaptively determines object-specific grouping granularity, while SCDM suppresses common structural components to emphasize local deviations. Anomalies are then identified by comparing each patch with its most similar intra-object counterparts. Extensive experiments demonstrate the effectiveness of PointSimAD for zero-shot 3D anomaly detection.

{\small
\bibliography{references}
\bibliographystyle{unsrtnat}
}

\end{document}